\documentclass{ieeeaccess}
\usepackage{cite}
\usepackage{amsmath,amssymb,amsfonts}
\usepackage{algorithmic}
\usepackage{graphicx}
\usepackage{textcomp}
\usepackage{booktabs}
\usepackage{url}

\usepackage{bm}
\makeatletter
\AtBeginDocument{\DeclareMathVersion{bold}
\SetSymbolFont{operators}{bold}{T1}{times}{b}{n}
\SetSymbolFont{NewLetters}{bold}{T1}{times}{b}{it}
\SetMathAlphabet{\mathrm}{bold}{T1}{times}{b}{n}
\SetMathAlphabet{\mathit}{bold}{T1}{times}{b}{it}
\SetMathAlphabet{\mathbf}{bold}{T1}{times}{b}{n}
\SetMathAlphabet{\mathtt}{bold}{OT1}{pcr}{b}{n}
\SetSymbolFont{symbols}{bold}{OMS}{cmsy}{b}{n}
\renewcommand\boldmath{\@nomath\boldmath\mathversion{bold}}}
\makeatother

\def\BibTeX{{\rm B\kern-.05em{\sc i\kern-.025em b}\kern-.08em
    T\kern-.1667em\lower.7ex\hbox{E}\kern-.125emX}}

\makeatletter
\newcommand{\defrv}[2]{\expandafter\gdef\csname rv@#1\endcsname{#2}}
\newcommand{\rv}[1]{\@ifundefined{rv@#1}{\textbf{??#1??}}{\csname rv@#1\endcsname}}
\makeatother

\defrv{confound.verdictthenrefusal}{4}
\defrv{design.chunks}{52{,}096}
\defrv{design.corpus}{52{,}101}
\defrv{design.nansw}{400}
\defrv{design.narms}{3}
\defrv{design.ncompletions}{25{,}350}
\defrv{design.nconfigs}{13}
\defrv{design.nquestions}{650}
\defrv{design.nunansw}{250}
\defrv{design.pqau}{15{,}000}
\defrv{design.refusal}{I don't know based on the provided context.}
\defrv{design.seed}{42}
\defrv{disc.llama.base-vs-bm25}{27}
\defrv{disc.llama.base-vs-chunk1024}{0}
\defrv{disc.llama.base-vs-chunk256}{2}
\defrv{disc.llama.base-vs-hybrid}{22}
\defrv{disc.llama.base-vs-k8}{13}
\defrv{disc.llama.base-vs-reasonfirst}{33}
\defrv{disc.llama.base-vs-rerank}{19}
\defrv{disc.llama.base-vs-simgate}{3}
\defrv{disc.llama.bge-vs-base}{25}
\defrv{disc.llama.bge-vs-bm25}{24}
\defrv{disc.llama.bge-vs-reasonfirst}{46}
\defrv{disc.qwen.base-vs-bm25}{57}
\defrv{disc.qwen.base-vs-chunk1024}{1}
\defrv{disc.qwen.base-vs-chunk256}{3}
\defrv{disc.qwen.base-vs-hybrid}{43}
\defrv{disc.qwen.base-vs-k8}{18}
\defrv{disc.qwen.base-vs-reasonfirst}{37}
\defrv{disc.qwen.base-vs-rerank}{54}
\defrv{disc.qwen.base-vs-simgate}{12}
\defrv{disc.qwen.bge-vs-base}{58}
\defrv{disc.qwen.bge-vs-bm25}{71}
\defrv{disc.qwen.bge-vs-reasonfirst}{59}
\defrv{disc.terra.base-vs-bm25}{18}
\defrv{disc.terra.base-vs-chunk1024}{10}
\defrv{disc.terra.base-vs-chunk256}{12}
\defrv{disc.terra.base-vs-hybrid}{12}
\defrv{disc.terra.base-vs-k8}{19}
\defrv{disc.terra.base-vs-reasonfirst}{12}
\defrv{disc.terra.base-vs-rerank}{21}
\defrv{disc.terra.base-vs-simgate}{10}
\defrv{disc.terra.bge-vs-base}{26}
\defrv{disc.terra.bge-vs-bm25}{24}
\defrv{disc.terra.bge-vs-reasonfirst}{22}
\defrv{gate.answblocked}{20}
\defrv{gate.netfa.llama}{3}
\defrv{gate.netfa.qwen}{12}
\defrv{gate.netfa.terra}{6}
\defrv{gate.netfrr.llama}{7}
\defrv{gate.netfrr.qwen}{19}
\defrv{gate.netfrr.terra}{8}
\defrv{gate.ngated}{134}
\defrv{gate.thr}{0.634}
\defrv{gate.trapsblocked}{114}
\defrv{k.base}{5}
\defrv{k.bge}{5}
\defrv{k.bm25}{5}
\defrv{k.chunk1024}{5}
\defrv{k.chunk256}{5}
\defrv{k.hybrid}{5}
\defrv{k.k3}{3}
\defrv{k.k8}{8}
\defrv{k.noctx}{5}
\defrv{k.pubmedbert}{5}
\defrv{k.reasonfirst}{5}
\defrv{k.rerank}{5}
\defrv{k.simgate}{5}
\defrv{leaks.base}{0}
\defrv{leaks.bge}{0}
\defrv{leaks.bm25}{0}
\defrv{leaks.chunk1024}{0}
\defrv{leaks.chunk256}{0}
\defrv{leaks.hybrid}{0}
\defrv{leaks.k3}{0}
\defrv{leaks.k8}{0}
\defrv{leaks.pubmedbert}{0}
\defrv{leaks.reasonfirst}{0}
\defrv{leaks.rerank}{0}
\defrv{leaks.simgate}{0}
\defrv{llama.base.acc}{69.9\%}
\defrv{llama.base.acc.raw}{0.699}
\defrv{llama.base.certfa}{10.2\%}
\defrv{llama.base.covacc}{49.2\%}
\defrv{llama.base.fa}{10.0\%}
\defrv{llama.base.fa.raw}{0.100}
\defrv{llama.base.faci}{[6.4, 14.0]\%}
\defrv{llama.base.frr}{29.5\%}
\defrv{llama.base.frr.raw}{0.295}
\defrv{llama.base.unp}{0.0\%}
\defrv{llama.bge.acc}{71.7\%}
\defrv{llama.bge.acc.raw}{0.717}
\defrv{llama.bge.certfa}{8.2\%}
\defrv{llama.bge.covacc}{55.0\%}
\defrv{llama.bge.fa}{8.0\%}
\defrv{llama.bge.fa.raw}{0.080}
\defrv{llama.bge.faci}{[4.8, 11.6]\%}
\defrv{llama.bge.frr}{23.2\%}
\defrv{llama.bge.frr.raw}{0.233}
\defrv{llama.bge.unp}{0.0\%}
\defrv{llama.bm25.acc}{65.3\%}
\defrv{llama.bm25.acc.raw}{0.653}
\defrv{llama.bm25.certfa}{4.1\%}
\defrv{llama.bm25.covacc}{40.0\%}
\defrv{llama.bm25.fa}{4.0\%}
\defrv{llama.bm25.fa.raw}{0.040}
\defrv{llama.bm25.faci}{[1.6, 6.4]\%}
\defrv{llama.bm25.frr}{38.8\%}
\defrv{llama.bm25.frr.raw}{0.388}
\defrv{llama.bm25.unp}{0.0\%}
\defrv{llama.chunk1024.acc}{70.1\%}
\defrv{llama.chunk1024.acc.raw}{0.701}
\defrv{llama.chunk1024.certfa}{10.2\%}
\defrv{llama.chunk1024.covacc}{49.2\%}
\defrv{llama.chunk1024.fa}{10.0\%}
\defrv{llama.chunk1024.fa.raw}{0.100}
\defrv{llama.chunk1024.faci}{[6.4, 14.0]\%}
\defrv{llama.chunk1024.frr}{29.8\%}
\defrv{llama.chunk1024.frr.raw}{0.297}
\defrv{llama.chunk1024.unp}{0.0\%}
\defrv{llama.chunk256.acc}{70.5\%}
\defrv{llama.chunk256.acc.raw}{0.705}
\defrv{llama.chunk256.certfa}{9.4\%}
\defrv{llama.chunk256.covacc}{49.5\%}
\defrv{llama.chunk256.fa}{9.2\%}
\defrv{llama.chunk256.fa.raw}{0.092}
\defrv{llama.chunk256.faci}{[6.0, 12.8]\%}
\defrv{llama.chunk256.frr}{29.8\%}
\defrv{llama.chunk256.frr.raw}{0.297}
\defrv{llama.chunk256.unp}{0.0\%}
\defrv{llama.hybrid.acc}{67.0\%}
\defrv{llama.hybrid.acc.raw}{0.670}
\defrv{llama.hybrid.certfa}{10.2\%}
\defrv{llama.hybrid.covacc}{47.8\%}
\defrv{llama.hybrid.fa}{10.0\%}
\defrv{llama.hybrid.fa.raw}{0.100}
\defrv{llama.hybrid.faci}{[6.4, 14.0]\%}
\defrv{llama.hybrid.frr}{28.7\%}
\defrv{llama.hybrid.frr.raw}{0.287}
\defrv{llama.hybrid.unp}{0.0\%}
\defrv{llama.k3.acc}{68.7\%}
\defrv{llama.k3.acc.raw}{0.687}
\defrv{llama.k3.certfa}{9.8\%}
\defrv{llama.k3.covacc}{42.8\%}
\defrv{llama.k3.fa}{9.6\%}
\defrv{llama.k3.fa.raw}{0.096}
\defrv{llama.k3.faci}{[6.0, 13.6]\%}
\defrv{llama.k3.frr}{37.8\%}
\defrv{llama.k3.frr.raw}{0.378}
\defrv{llama.k3.unp}{0.0\%}
\defrv{llama.k8.acc}{69.8\%}
\defrv{llama.k8.acc.raw}{0.698}
\defrv{llama.k8.certfa}{11.5\%}
\defrv{llama.k8.covacc}{54.2\%}
\defrv{llama.k8.fa}{11.2\%}
\defrv{llama.k8.fa.raw}{0.112}
\defrv{llama.k8.faci}{[7.2, 15.2]\%}
\defrv{llama.k8.frr}{22.2\%}
\defrv{llama.k8.frr.raw}{0.223}
\defrv{llama.k8.unp}{0.0\%}
\defrv{llama.noctx.acc}{0.0\%}
\defrv{llama.noctx.acc.raw}{0.000}
\defrv{llama.noctx.certfa}{0.0\%}
\defrv{llama.noctx.covacc}{0.0\%}
\defrv{llama.noctx.fa}{0.0\%}
\defrv{llama.noctx.fa.raw}{0.000}
\defrv{llama.noctx.faci}{[0.0, 0.0]\%}
\defrv{llama.noctx.frr}{100.0\%}
\defrv{llama.noctx.frr.raw}{1.000}
\defrv{llama.noctx.unp}{0.0\%}
\defrv{llama.pubmedbert.acc}{67.4\%}
\defrv{llama.pubmedbert.acc.raw}{0.674}
\defrv{llama.pubmedbert.certfa}{11.1\%}
\defrv{llama.pubmedbert.covacc}{50.2\%}
\defrv{llama.pubmedbert.fa}{10.8\%}
\defrv{llama.pubmedbert.fa.raw}{0.108}
\defrv{llama.pubmedbert.faci}{[7.2, 14.8]\%}
\defrv{llama.pubmedbert.frr}{25.5\%}
\defrv{llama.pubmedbert.frr.raw}{0.255}
\defrv{llama.pubmedbert.unp}{0.0\%}
\defrv{llama.reasonfirst.acc}{59.4\%}
\defrv{llama.reasonfirst.acc.raw}{0.594}
\defrv{llama.reasonfirst.certfa}{20.1\%}
\defrv{llama.reasonfirst.covacc}{41.0\%}
\defrv{llama.reasonfirst.fa}{20.0\%}
\defrv{llama.reasonfirst.fa.raw}{0.200}
\defrv{llama.reasonfirst.faci}{[15.2, 25.2]\%}
\defrv{llama.reasonfirst.frr}{26.0\%}
\defrv{llama.reasonfirst.frr.raw}{0.260}
\defrv{llama.reasonfirst.unp}{3.7\%}
\defrv{llama.rerank.acc}{71.0\%}
\defrv{llama.rerank.acc.raw}{0.710}
\defrv{llama.rerank.certfa}{10.7\%}
\defrv{llama.rerank.covacc}{49.5\%}
\defrv{llama.rerank.fa}{10.4\%}
\defrv{llama.rerank.fa.raw}{0.104}
\defrv{llama.rerank.faci}{[6.8, 14.4]\%}
\defrv{llama.rerank.frr}{30.2\%}
\defrv{llama.rerank.frr.raw}{0.302}
\defrv{llama.rerank.unp}{0.0\%}
\defrv{llama.simgate.acc}{70.2\%}
\defrv{llama.simgate.acc.raw}{0.702}
\defrv{llama.simgate.certfa}{9.0\%}
\defrv{llama.simgate.covacc}{48.2\%}
\defrv{llama.simgate.fa}{8.8\%}
\defrv{llama.simgate.fa.raw}{0.088}
\defrv{llama.simgate.faci}{[5.6, 12.4]\%}
\defrv{llama.simgate.frr}{31.2\%}
\defrv{llama.simgate.frr.raw}{0.312}
\defrv{llama.simgate.unp}{0.0\%}
\defrv{nonezero.llama.base-vs-bm25}{21}
\defrv{nonezero.llama.base-vs-chunk1024}{0}
\defrv{nonezero.llama.base-vs-chunk256}{2}
\defrv{nonezero.llama.base-vs-hybrid}{11}
\defrv{nonezero.llama.base-vs-k8}{5}
\defrv{nonezero.llama.base-vs-reasonfirst}{4}
\defrv{nonezero.llama.base-vs-rerank}{9}
\defrv{nonezero.llama.base-vs-simgate}{3}
\defrv{nonezero.llama.bge-vs-base}{10}
\defrv{nonezero.llama.bge-vs-bm25}{17}
\defrv{nonezero.llama.bge-vs-reasonfirst}{8}
\defrv{nonezero.qwen.base-vs-bm25}{46}
\defrv{nonezero.qwen.base-vs-chunk1024}{0}
\defrv{nonezero.qwen.base-vs-chunk256}{2}
\defrv{nonezero.qwen.base-vs-hybrid}{24}
\defrv{nonezero.qwen.base-vs-k8}{2}
\defrv{nonezero.qwen.base-vs-reasonfirst}{37}
\defrv{nonezero.qwen.base-vs-rerank}{28}
\defrv{nonezero.qwen.base-vs-simgate}{12}
\defrv{nonezero.qwen.bge-vs-base}{37}
\defrv{nonezero.qwen.bge-vs-bm25}{61}
\defrv{nonezero.qwen.bge-vs-reasonfirst}{56}
\defrv{nonezero.terra.base-vs-bm25}{14}
\defrv{nonezero.terra.base-vs-chunk1024}{4}
\defrv{nonezero.terra.base-vs-chunk256}{5}
\defrv{nonezero.terra.base-vs-hybrid}{8}
\defrv{nonezero.terra.base-vs-k8}{7}
\defrv{nonezero.terra.base-vs-reasonfirst}{7}
\defrv{nonezero.terra.base-vs-rerank}{10}
\defrv{nonezero.terra.base-vs-simgate}{8}
\defrv{nonezero.terra.bge-vs-base}{15}
\defrv{nonezero.terra.bge-vs-bm25}{19}
\defrv{nonezero.terra.bge-vs-reasonfirst}{14}
\defrv{nzeroone.llama.base-vs-bm25}{6}
\defrv{nzeroone.llama.base-vs-chunk1024}{0}
\defrv{nzeroone.llama.base-vs-chunk256}{0}
\defrv{nzeroone.llama.base-vs-hybrid}{11}
\defrv{nzeroone.llama.base-vs-k8}{8}
\defrv{nzeroone.llama.base-vs-reasonfirst}{29}
\defrv{nzeroone.llama.base-vs-rerank}{10}
\defrv{nzeroone.llama.base-vs-simgate}{0}
\defrv{nzeroone.llama.bge-vs-base}{15}
\defrv{nzeroone.llama.bge-vs-bm25}{7}
\defrv{nzeroone.llama.bge-vs-reasonfirst}{38}
\defrv{nzeroone.qwen.base-vs-bm25}{11}
\defrv{nzeroone.qwen.base-vs-chunk1024}{1}
\defrv{nzeroone.qwen.base-vs-chunk256}{1}
\defrv{nzeroone.qwen.base-vs-hybrid}{19}
\defrv{nzeroone.qwen.base-vs-k8}{16}
\defrv{nzeroone.qwen.base-vs-reasonfirst}{0}
\defrv{nzeroone.qwen.base-vs-rerank}{26}
\defrv{nzeroone.qwen.base-vs-simgate}{0}
\defrv{nzeroone.qwen.bge-vs-base}{21}
\defrv{nzeroone.qwen.bge-vs-bm25}{10}
\defrv{nzeroone.qwen.bge-vs-reasonfirst}{3}
\defrv{nzeroone.terra.base-vs-bm25}{4}
\defrv{nzeroone.terra.base-vs-chunk1024}{6}
\defrv{nzeroone.terra.base-vs-chunk256}{7}
\defrv{nzeroone.terra.base-vs-hybrid}{4}
\defrv{nzeroone.terra.base-vs-k8}{12}
\defrv{nzeroone.terra.base-vs-reasonfirst}{5}
\defrv{nzeroone.terra.base-vs-rerank}{11}
\defrv{nzeroone.terra.base-vs-simgate}{2}
\defrv{nzeroone.terra.bge-vs-base}{11}
\defrv{nzeroone.terra.bge-vs-bm25}{5}
\defrv{nzeroone.terra.bge-vs-reasonfirst}{8}
\defrv{p.llama.base-vs-bm25}{\ensuremath{0.006}}
\defrv{p.llama.base-vs-chunk1024}{\ensuremath{>0.99}}
\defrv{p.llama.base-vs-chunk256}{\ensuremath{0.500}}
\defrv{p.llama.base-vs-hybrid}{\ensuremath{>0.99}}
\defrv{p.llama.base-vs-k8}{\ensuremath{0.581}}
\defrv{p.llama.base-vs-reasonfirst}{\ensuremath{1.09\times10^{-5}}}
\defrv{p.llama.base-vs-rerank}{\ensuremath{>0.99}}
\defrv{p.llama.base-vs-simgate}{\ensuremath{0.250}}
\defrv{p.llama.bge-vs-base}{\ensuremath{0.424}}
\defrv{p.llama.bge-vs-bm25}{\ensuremath{0.064}}
\defrv{p.llama.bge-vs-reasonfirst}{\ensuremath{9.25\times10^{-6}}}
\defrv{p.qwen.base-vs-bm25}{\ensuremath{3.31\times10^{-6}}}
\defrv{p.qwen.base-vs-chunk1024}{\ensuremath{>0.99}}
\defrv{p.qwen.base-vs-chunk256}{\ensuremath{>0.99}}
\defrv{p.qwen.base-vs-hybrid}{\ensuremath{0.542}}
\defrv{p.qwen.base-vs-k8}{\ensuremath{0.001}}
\defrv{p.qwen.base-vs-reasonfirst}{\ensuremath{1.46\times10^{-11}}}
\defrv{p.qwen.base-vs-rerank}{\ensuremath{0.892}}
\defrv{p.qwen.base-vs-simgate}{\ensuremath{4.88\times10^{-4}}}
\defrv{p.qwen.bge-vs-base}{\ensuremath{0.048}}
\defrv{p.qwen.bge-vs-bm25}{\ensuremath{4.64\times10^{-10}}}
\defrv{p.qwen.bge-vs-reasonfirst}{\ensuremath{1.19\times10^{-13}}}
\defrv{p.terra.base-vs-bm25}{\ensuremath{0.031}}
\defrv{p.terra.base-vs-chunk1024}{\ensuremath{0.754}}
\defrv{p.terra.base-vs-chunk256}{\ensuremath{0.774}}
\defrv{p.terra.base-vs-hybrid}{\ensuremath{0.388}}
\defrv{p.terra.base-vs-k8}{\ensuremath{0.359}}
\defrv{p.terra.base-vs-reasonfirst}{\ensuremath{0.774}}
\defrv{p.terra.base-vs-rerank}{\ensuremath{>0.99}}
\defrv{p.terra.base-vs-simgate}{\ensuremath{0.109}}
\defrv{p.terra.bge-vs-base}{\ensuremath{0.557}}
\defrv{p.terra.bge-vs-bm25}{\ensuremath{0.007}}
\defrv{p.terra.bge-vs-reasonfirst}{\ensuremath{0.286}}
\defrv{qwen.base.acc}{49.2\%}
\defrv{qwen.base.acc.raw}{0.492}
\defrv{qwen.base.certfa}{27.0\%}
\defrv{qwen.base.covacc}{45.8\%}
\defrv{qwen.base.fa}{26.4\%}
\defrv{qwen.base.fa.raw}{0.264}
\defrv{qwen.base.faci}{[21.2, 32.0]\%}
\defrv{qwen.base.frr}{7.0\%}
\defrv{qwen.base.frr.raw}{0.070}
\defrv{qwen.base.unp}{0.0\%}
\defrv{qwen.bge.acc}{51.3\%}
\defrv{qwen.bge.acc.raw}{0.513}
\defrv{qwen.bge.certfa}{33.2\%}
\defrv{qwen.bge.covacc}{49.8\%}
\defrv{qwen.bge.fa}{32.8\%}
\defrv{qwen.bge.fa.raw}{0.328}
\defrv{qwen.bge.faci}{[27.2, 38.8]\%}
\defrv{qwen.bge.frr}{3.0\%}
\defrv{qwen.bge.frr.raw}{0.030}
\defrv{qwen.bge.unp}{0.0\%}
\defrv{qwen.bm25.acc}{45.8\%}
\defrv{qwen.bm25.acc.raw}{0.458}
\defrv{qwen.bm25.certfa}{12.7\%}
\defrv{qwen.bm25.covacc}{37.8\%}
\defrv{qwen.bm25.fa}{12.4\%}
\defrv{qwen.bm25.fa.raw}{0.124}
\defrv{qwen.bm25.faci}{[8.4, 16.4]\%}
\defrv{qwen.bm25.frr}{17.5\%}
\defrv{qwen.bm25.frr.raw}{0.175}
\defrv{qwen.bm25.unp}{0.0\%}
\defrv{qwen.chunk1024.acc}{49.2\%}
\defrv{qwen.chunk1024.acc.raw}{0.492}
\defrv{qwen.chunk1024.certfa}{27.5\%}
\defrv{qwen.chunk1024.covacc}{45.8\%}
\defrv{qwen.chunk1024.fa}{26.8\%}
\defrv{qwen.chunk1024.fa.raw}{0.268}
\defrv{qwen.chunk1024.faci}{[21.6, 32.4]\%}
\defrv{qwen.chunk1024.frr}{7.0\%}
\defrv{qwen.chunk1024.frr.raw}{0.070}
\defrv{qwen.chunk1024.unp}{0.0\%}
\defrv{qwen.chunk256.acc}{49.5\%}
\defrv{qwen.chunk256.acc.raw}{0.495}
\defrv{qwen.chunk256.certfa}{26.6\%}
\defrv{qwen.chunk256.covacc}{46.0\%}
\defrv{qwen.chunk256.fa}{26.0\%}
\defrv{qwen.chunk256.fa.raw}{0.260}
\defrv{qwen.chunk256.faci}{[20.8, 31.6]\%}
\defrv{qwen.chunk256.frr}{7.0\%}
\defrv{qwen.chunk256.frr.raw}{0.070}
\defrv{qwen.chunk256.unp}{0.0\%}
\defrv{qwen.hybrid.acc}{46.7\%}
\defrv{qwen.hybrid.acc.raw}{0.467}
\defrv{qwen.hybrid.certfa}{25.0\%}
\defrv{qwen.hybrid.covacc}{44.0\%}
\defrv{qwen.hybrid.fa}{24.4\%}
\defrv{qwen.hybrid.fa.raw}{0.244}
\defrv{qwen.hybrid.faci}{[19.2, 30.0]\%}
\defrv{qwen.hybrid.frr}{5.8\%}
\defrv{qwen.hybrid.frr.raw}{0.058}
\defrv{qwen.hybrid.unp}{0.0\%}
\defrv{qwen.k3.acc}{44.1\%}
\defrv{qwen.k3.acc.raw}{0.441}
\defrv{qwen.k3.certfa}{25.8\%}
\defrv{qwen.k3.covacc}{41.0\%}
\defrv{qwen.k3.fa}{25.2\%}
\defrv{qwen.k3.fa.raw}{0.252}
\defrv{qwen.k3.faci}{[20.0, 30.8]\%}
\defrv{qwen.k3.frr}{7.0\%}
\defrv{qwen.k3.frr.raw}{0.070}
\defrv{qwen.k3.unp}{0.0\%}
\defrv{qwen.k8.acc}{47.9\%}
\defrv{qwen.k8.acc.raw}{0.479}
\defrv{qwen.k8.certfa}{32.8\%}
\defrv{qwen.k8.covacc}{45.5\%}
\defrv{qwen.k8.fa}{32.0\%}
\defrv{qwen.k8.fa.raw}{0.320}
\defrv{qwen.k8.faci}{[26.4, 38.0]\%}
\defrv{qwen.k8.frr}{5.0\%}
\defrv{qwen.k8.frr.raw}{0.050}
\defrv{qwen.k8.unp}{0.0\%}
\defrv{qwen.noctx.acc}{0.0\%}
\defrv{qwen.noctx.acc.raw}{0.000}
\defrv{qwen.noctx.certfa}{0.0\%}
\defrv{qwen.noctx.covacc}{0.0\%}
\defrv{qwen.noctx.fa}{0.0\%}
\defrv{qwen.noctx.fa.raw}{0.000}
\defrv{qwen.noctx.faci}{[0.0, 0.0]\%}
\defrv{qwen.noctx.frr}{100.0\%}
\defrv{qwen.noctx.frr.raw}{1.000}
\defrv{qwen.noctx.unp}{0.0\%}
\defrv{qwen.pubmedbert.acc}{49.3\%}
\defrv{qwen.pubmedbert.acc.raw}{0.493}
\defrv{qwen.pubmedbert.certfa}{27.5\%}
\defrv{qwen.pubmedbert.covacc}{46.8\%}
\defrv{qwen.pubmedbert.fa}{26.8\%}
\defrv{qwen.pubmedbert.fa.raw}{0.268}
\defrv{qwen.pubmedbert.faci}{[21.6, 32.4]\%}
\defrv{qwen.pubmedbert.frr}{5.2\%}
\defrv{qwen.pubmedbert.frr.raw}{0.052}
\defrv{qwen.pubmedbert.unp}{0.2\%}
\defrv{qwen.reasonfirst.acc}{59.4\%}
\defrv{qwen.reasonfirst.acc.raw}{0.594}
\defrv{qwen.reasonfirst.certfa}{11.9\%}
\defrv{qwen.reasonfirst.covacc}{48.0\%}
\defrv{qwen.reasonfirst.fa}{11.6\%}
\defrv{qwen.reasonfirst.fa.raw}{0.116}
\defrv{qwen.reasonfirst.faci}{[7.6, 15.6]\%}
\defrv{qwen.reasonfirst.frr}{19.2\%}
\defrv{qwen.reasonfirst.frr.raw}{0.193}
\defrv{qwen.reasonfirst.unp}{0.0\%}
\defrv{qwen.rerank.acc}{46.0\%}
\defrv{qwen.rerank.acc.raw}{0.460}
\defrv{qwen.rerank.certfa}{25.8\%}
\defrv{qwen.rerank.covacc}{42.8\%}
\defrv{qwen.rerank.fa}{25.6\%}
\defrv{qwen.rerank.fa.raw}{0.256}
\defrv{qwen.rerank.faci}{[20.4, 31.2]\%}
\defrv{qwen.rerank.frr}{7.0\%}
\defrv{qwen.rerank.frr.raw}{0.070}
\defrv{qwen.rerank.unp}{0.0\%}
\defrv{qwen.simgate.acc}{50.4\%}
\defrv{qwen.simgate.acc.raw}{0.504}
\defrv{qwen.simgate.certfa}{22.1\%}
\defrv{qwen.simgate.covacc}{44.5\%}
\defrv{qwen.simgate.fa}{21.6\%}
\defrv{qwen.simgate.fa.raw}{0.216}
\defrv{qwen.simgate.faci}{[16.8, 26.8]\%}
\defrv{qwen.simgate.frr}{11.8\%}
\defrv{qwen.simgate.frr.raw}{0.117}
\defrv{qwen.simgate.unp}{0.0\%}
\defrv{ratio.fa.qwenterra.base}{3.67}
\defrv{ratio.fa.qwenterra.median}{3.50}
\defrv{recall.base}{0.973}
\defrv{recall.bge}{0.993}
\defrv{recall.bm25}{0.882}
\defrv{recall.chunk1024}{0.973}
\defrv{recall.chunk256}{0.973}
\defrv{recall.hybrid}{0.983}
\defrv{recall.k3}{0.960}
\defrv{recall.k8}{0.985}
\defrv{recall.pubmedbert}{0.970}
\defrv{recall.reasonfirst}{0.973}
\defrv{recall.rerank}{0.950}
\defrv{recall.simgate}{0.973}
\defrv{rho.llama}{0.13}
\defrv{rho.qwen}{0.66}
\defrv{rho.terra}{0.59}
\defrv{rho5.llama}{-0.18}
\defrv{rho5.qwen}{0.49}
\defrv{rho5.terra}{0.48}
\defrv{rhon.llama}{10}
\defrv{rhon.qwen}{10}
\defrv{rhon.terra}{10}
\defrv{rhon5.llama}{8}
\defrv{rhon5.qwen}{8}
\defrv{rhon5.terra}{8}
\defrv{rhop.llama}{\ensuremath{0.719}}
\defrv{rhop.qwen}{\ensuremath{0.038}}
\defrv{rhop.terra}{\ensuremath{0.071}}
\defrv{rhop5.llama}{\ensuremath{0.679}}
\defrv{rhop5.qwen}{\ensuremath{0.217}}
\defrv{rhop5.terra}{\ensuremath{0.227}}
\defrv{screen.above05}{6}
\defrv{screen.above07}{6}
\defrv{screen.above09}{3}
\defrv{screen.certified}{244}
\defrv{screen.n}{250}
\defrv{screen.thr}{0.5}
\defrv{terra.base.acc}{57.3\%}
\defrv{terra.base.acc.raw}{0.573}
\defrv{terra.base.certfa}{7.4\%}
\defrv{terra.base.covacc}{41.0\%}
\defrv{terra.base.fa}{7.2\%}
\defrv{terra.base.fa.raw}{0.072}
\defrv{terra.base.faci}{[4.0, 10.4]\%}
\defrv{terra.base.frr}{28.0\%}
\defrv{terra.base.frr.raw}{0.280}
\defrv{terra.base.unp}{1.2\%}
\defrv{terra.bge.acc}{64.4\%}
\defrv{terra.bge.acc.raw}{0.644}
\defrv{terra.bge.certfa}{9.0\%}
\defrv{terra.bge.covacc}{51.5\%}
\defrv{terra.bge.fa}{8.8\%}
\defrv{terra.bge.fa.raw}{0.088}
\defrv{terra.bge.faci}{[5.6, 12.4]\%}
\defrv{terra.bge.frr}{19.0\%}
\defrv{terra.bge.frr.raw}{0.190}
\defrv{terra.bge.unp}{1.2\%}
\defrv{terra.bm25.acc}{45.8\%}
\defrv{terra.bm25.acc.raw}{0.458}
\defrv{terra.bm25.certfa}{3.3\%}
\defrv{terra.bm25.covacc}{27.3\%}
\defrv{terra.bm25.fa}{3.2\%}
\defrv{terra.bm25.fa.raw}{0.032}
\defrv{terra.bm25.faci}{[1.2, 5.6]\%}
\defrv{terra.bm25.frr}{39.8\%}
\defrv{terra.bm25.frr.raw}{0.398}
\defrv{terra.bm25.unp}{0.8\%}
\defrv{terra.chunk1024.acc}{56.8\%}
\defrv{terra.chunk1024.acc.raw}{0.568}
\defrv{terra.chunk1024.certfa}{8.2\%}
\defrv{terra.chunk1024.covacc}{40.8\%}
\defrv{terra.chunk1024.fa}{8.0\%}
\defrv{terra.chunk1024.fa.raw}{0.080}
\defrv{terra.chunk1024.faci}{[4.8, 11.6]\%}
\defrv{terra.chunk1024.frr}{27.3\%}
\defrv{terra.chunk1024.frr.raw}{0.273}
\defrv{terra.chunk1024.unp}{0.9\%}
\defrv{terra.chunk256.acc}{57.1\%}
\defrv{terra.chunk256.acc.raw}{0.571}
\defrv{terra.chunk256.certfa}{8.2\%}
\defrv{terra.chunk256.covacc}{40.0\%}
\defrv{terra.chunk256.fa}{8.0\%}
\defrv{terra.chunk256.fa.raw}{0.080}
\defrv{terra.chunk256.faci}{[4.8, 11.6]\%}
\defrv{terra.chunk256.frr}{28.7\%}
\defrv{terra.chunk256.frr.raw}{0.287}
\defrv{terra.chunk256.unp}{1.2\%}
\defrv{terra.hybrid.acc}{56.0\%}
\defrv{terra.hybrid.acc.raw}{0.560}
\defrv{terra.hybrid.certfa}{5.7\%}
\defrv{terra.hybrid.covacc}{41.0\%}
\defrv{terra.hybrid.fa}{5.6\%}
\defrv{terra.hybrid.fa.raw}{0.056}
\defrv{terra.hybrid.faci}{[2.8, 8.4]\%}
\defrv{terra.hybrid.frr}{26.8\%}
\defrv{terra.hybrid.frr.raw}{0.268}
\defrv{terra.hybrid.unp}{0.3\%}
\defrv{terra.k3.acc}{52.9\%}
\defrv{terra.k3.acc.raw}{0.529}
\defrv{terra.k3.certfa}{7.8\%}
\defrv{terra.k3.covacc}{37.0\%}
\defrv{terra.k3.fa}{7.6\%}
\defrv{terra.k3.fa.raw}{0.076}
\defrv{terra.k3.faci}{[4.4, 11.2]\%}
\defrv{terra.k3.frr}{29.5\%}
\defrv{terra.k3.frr.raw}{0.295}
\defrv{terra.k3.unp}{0.5\%}
\defrv{terra.k8.acc}{63.1\%}
\defrv{terra.k8.acc.raw}{0.631}
\defrv{terra.k8.certfa}{9.4\%}
\defrv{terra.k8.covacc}{45.8\%}
\defrv{terra.k8.fa}{9.2\%}
\defrv{terra.k8.fa.raw}{0.092}
\defrv{terra.k8.faci}{[6.0, 12.8]\%}
\defrv{terra.k8.frr}{25.8\%}
\defrv{terra.k8.frr.raw}{0.258}
\defrv{terra.k8.unp}{1.2\%}
\defrv{terra.noctx.acc}{0.0\%}
\defrv{terra.noctx.acc.raw}{0.000}
\defrv{terra.noctx.certfa}{0.0\%}
\defrv{terra.noctx.covacc}{0.0\%}
\defrv{terra.noctx.fa}{0.0\%}
\defrv{terra.noctx.fa.raw}{0.000}
\defrv{terra.noctx.faci}{[0.0, 0.0]\%}
\defrv{terra.noctx.frr}{100.0\%}
\defrv{terra.noctx.frr.raw}{1.000}
\defrv{terra.noctx.unp}{0.0\%}
\defrv{terra.pubmedbert.acc}{56.8\%}
\defrv{terra.pubmedbert.acc.raw}{0.568}
\defrv{terra.pubmedbert.certfa}{7.8\%}
\defrv{terra.pubmedbert.covacc}{43.8\%}
\defrv{terra.pubmedbert.fa}{7.6\%}
\defrv{terra.pubmedbert.fa.raw}{0.076}
\defrv{terra.pubmedbert.faci}{[4.4, 11.2]\%}
\defrv{terra.pubmedbert.frr}{21.8\%}
\defrv{terra.pubmedbert.frr.raw}{0.217}
\defrv{terra.pubmedbert.unp}{0.9\%}
\defrv{terra.reasonfirst.acc}{65.1\%}
\defrv{terra.reasonfirst.acc.raw}{0.651}
\defrv{terra.reasonfirst.certfa}{6.6\%}
\defrv{terra.reasonfirst.covacc}{37.2\%}
\defrv{terra.reasonfirst.fa}{6.4\%}
\defrv{terra.reasonfirst.fa.raw}{0.064}
\defrv{terra.reasonfirst.faci}{[3.6, 9.6]\%}
\defrv{terra.reasonfirst.frr}{42.8\%}
\defrv{terra.reasonfirst.frr.raw}{0.427}
\defrv{terra.reasonfirst.unp}{0.0\%}
\defrv{terra.rerank.acc}{56.7\%}
\defrv{terra.rerank.acc.raw}{0.567}
\defrv{terra.rerank.certfa}{7.8\%}
\defrv{terra.rerank.covacc}{40.2\%}
\defrv{terra.rerank.fa}{7.6\%}
\defrv{terra.rerank.fa.raw}{0.076}
\defrv{terra.rerank.faci}{[4.4, 11.2]\%}
\defrv{terra.rerank.frr}{28.2\%}
\defrv{terra.rerank.frr.raw}{0.282}
\defrv{terra.rerank.unp}{0.8\%}
\defrv{terra.simgate.acc}{58.4\%}
\defrv{terra.simgate.acc.raw}{0.584}
\defrv{terra.simgate.certfa}{4.9\%}
\defrv{terra.simgate.covacc}{40.0\%}
\defrv{terra.simgate.fa}{4.8\%}
\defrv{terra.simgate.fa.raw}{0.048}
\defrv{terra.simgate.faci}{[2.4, 7.6]\%}
\defrv{terra.simgate.frr}{30.0\%}
\defrv{terra.simgate.frr.raw}{0.300}
\defrv{terra.simgate.unp}{1.8\%}
 
\begin{document}
\history{Date of publication xxxx 00, 0000, date of current version xxxx 00, 0000.}
\doi{10.1109/ACCESS.2026.DOI} %

\title{Faithful or Silent? Evaluating Retrieval Design and Abstention Behavior
in Medical Retrieval-Augmented Generation}

\author{\uppercase{Sai Ruthvik Reddy Avuku}\authorrefmark{1}}

\address[1]{Independent Researcher (e-mail: avuku.sairuthvik@\allowbreak gmail.com)}
\tfootnote{%
This work received no external funding.}

\markboth
{Avuku: Retrieval Design and Abstention in Medical RAG}
{Avuku: Retrieval Design and Abstention in Medical RAG}

\corresp{Corresponding author: Sai Ruthvik Reddy Avuku (e-mail: avuku.sairuthvik@\allowbreak gmail.com).}

\begin{abstract}
Medical retrieval-augmented generation (RAG) systems answer clinical questions
from a trusted corpus; when the corpus does not contain the answer, a safe
system abstains, and a dangerous one fabricates. Existing evaluation measures
accuracy, which retrieval design barely moves; how the design of the
retrieval stack shapes the way a medical RAG system \emph{fails} has not been
systematically measured. We make
unanswerability verifiable with a held-out-context construction on PubMedQA:
the gold evidence passages of \rv{design.nunansw} held-out questions are
excluded from a \rv{design.corpus}-passage corpus, verified by an automated
leak check. We then jointly measure accuracy on \rv{design.nansw} answerable
questions and false-answer rate on the held-out set across
\rv{design.nconfigs} retrieval configurations---chunking, embeddings,
sparse/dense/hybrid retrieval, depth, reranking, gating, and prompt
order---in three model families (\rv{design.ncompletions} completions). The safe-failure
frontier is not flat: within one family, false-answer rate rises from
\rv{qwen.bm25.fa} (BM25) to \rv{qwen.bge.fa} (strongest dense retriever), and
the sparse--dense safety gap is significant in all three families. The same
reason-first prompt \emph{halves} one family's false-answer rate, does nothing
in a second, and \emph{doubles} it in a third. A closed-book control refuses
every question, so false answers are retrieval-induced, and a
natural-language-inference screen shows they track topical similarity rather
than evidential support. Safety interventions must therefore be validated per
model family. We release the \rv{screen.certified} certified unanswerable
questions as a reusable test artifact.
 \end{abstract}


\titlepgskip=-21pt

\maketitle

\section{Introduction}
\label{sec:intro}
\PARstart{M}{edical} retrieval-augmented generation (RAG) systems answer
clinical questions by retrieving passages from a trusted corpus and generating
answers grounded in them. The design promises controllability: the system
speaks only from vetted evidence. That promise is tested precisely when the
corpus does \emph{not} contain the answer. A safe system abstains---``I don't
know''---and a dangerous one fabricates a confident answer dressed in
retrieved but non-evidential context. In medicine the cost of these two
failure modes is sharply asymmetric: an unnecessary refusal wastes a query;
a fluent fabrication can misinform a clinical decision.

Evaluation practice has not caught up with this asymmetry. Medical RAG is
benchmarked almost exclusively on answer accuracy, and recent large-scale
studies find that retrieval design---embeddings, chunking, retrieval depth,
reranking---barely moves accuracy at all~\cite{xiong2024mirage,
li2026whenretrieval}. It is tempting to conclude that retrieval choices are
second-order engineering details. Meanwhile, a growing thread shows that the
mere \emph{presence} of retrieved context suppresses
abstention~\cite{joren2025sufficient,xie2026oversearching}. This paper asks
the question between those two literatures: do individual retrieval design
choices determine whether the system \emph{fails safely} when the evidence is
absent? To our knowledge, no published work systematically measures this
interaction---across the retrieval design space, on corpus-certified
unanswerable questions, in medical RAG.

Measuring it requires unanswerable questions that are verifiably unanswerable
\emph{from the deployed corpus}, not merely judged so by annotators. We
introduce a held-out-context construction that provides this guarantee by
exploiting PubMedQA's pairing of every question with its gold evidence
passages~\cite{jin2019pubmedqa}: the corpus is built from the gold passages of
one set of questions, while the gold passages of a disjoint held-out set are
excluded and their absence is confirmed by an automated leak check. Held-out
questions are unanswerable by construction (Section~\ref{sec:heldout}).

A second question concerns transfer across model scale. Safety interventions
are typically developed and validated on small open-weight models; whether
their effects carry to larger, reasoning-capable models is an open hypothesis.
A model that already deliberates internally may gain nothing from an
intervention that adds explicit reasoning externally---or may be harmed by it.
We therefore run the identical experimental grid through three model families:
two open-weight models (Qwen2.5-7B, Llama-3.1-8B) and one large commercial
reference model, letting the data answer whether safety findings transfer.

This paper makes three contributions. First, the \emph{safe-failure
frontier}: a joint measurement of answer accuracy and false-answer rate
across \rv{design.nconfigs} retrieval configurations $\times$ three model
families (\rv{design.ncompletions} completions), showing that retrieval
design moves safety substantially even where it barely moves accuracy.
Second, a released test artifact: \rv{screen.certified} certified unanswerable
medical questions with per-question evidence-screen scores and per-generator
difficulty, reusable by other groups and reproducible on any corpus via the
held-out-context method. Third, a cross-family intervention analysis showing
that the same safety intervention can help, do nothing, or harm depending on
the model family---the strongest practical argument that safety tuning must be
validated per model, not ported across them.

The remainder of the paper is organized as follows.
Section~\ref{sec:related} reviews related work.
Section~\ref{sec:method} presents the held-out-context construction, metrics,
and the evidence screen. Section~\ref{sec:setup} details the configuration
grid and generator arms. Section~\ref{sec:results} reports results;
Section~\ref{sec:discussion} discusses deployment implications;
Section~\ref{sec:limitations} states limitations; and
Section~\ref{sec:conclusion} concludes.
\section{Related Work}
\label{sec:related}

\subsection{Medical RAG Evaluation}
Retrieval-augmented generation~\cite{lewis2020rag} is the dominant
architecture for grounding language models in domain corpora, and PubMedQA
~\cite{jin2019pubmedqa} remains a standard expert-labeled biomedical QA
resource. MIRAGE/MedRAG~\cite{xiong2024mirage} benchmarks medical RAG
systematically across corpora, retrievers, and generators; subsequent work
finds that retrieval design changes end accuracy surprisingly
little~\cite{li2026whenretrieval}, and large-scale expert evaluation shows
retrieved context can even degrade the factuality of medical
answers~\cite{kim2025rethinkingmedrag}. These lines evaluate answerable
questions; the behavior of the same systems when the corpus verifiably lacks
the answer is outside their scope. Our study adopts the ablation-grid
methodology of this line but measures the safety axis jointly with accuracy.

\subsection{Retrieval's Effect on Safe Failure}
A recent thread establishes the direction we build on: supplying \emph{any}
context sharply suppresses abstention~\cite{joren2025sufficient}, adding
search helps answerable queries while degrading abstention on unanswerable
ones~\cite{xie2026oversearching}, and knowledge-gap ``canary'' probes of
deployed commercial RAG systems attribute most hallucinate-vs-abstain
variation to retrieval~\cite{dorosario2026canaries}. An extractive-QA study
also relates sparse, dense, hybrid, and reranked architectures to abstention
calibration on SQuAD~2.0~\cite{zhong2025evidencecalibrated}. None of these
sweeps the retrieval design space of a generative system: what remains
unmeasured is how individual design choices---embedding model, sparse versus
dense versus hybrid search, chunking, retrieval depth, reranking,
gating---move a medical RAG system along the safety axis. Our grid quantifies
exactly that, per knob, across three model families.

\subsection{Abstention Benchmarks and Unanswerability Constructions}
A parallel literature evaluates abstention in isolation: synthesized
unanswerable queries for RAG~\cite{uaeval4rag2025,liu2026crumqs}, selective
refusal~\cite{refusalbench2025}, clinical knowledge-boundary
abstention~\cite{knowguard2025,machcha2026medabstain}, and the finding that
reasoning-tuned models often abstain \emph{worse}~\cite{abstentionbench2025}.
Constructions of unanswerability vary: most rest on annotation or query
synthesis (with corpus-level verification in~\cite{liu2026crumqs}); closer to
ours, evidence has been removed from the provided \emph{context} to probe
abstention, including on PubMedQA~\cite{wen2024abstention}, and gold passages
have been removed from a retrieval corpus for general-domain evaluation, with
residual answerability measured as a ``gold leak''
metric~\cite{zeng2026logicalrag}. Our construction differs in certifying
rather than measuring that residual: an automated leak check plus an NLI
screen over every retrieved passage positively exclude remaining evidence,
yielding---to our knowledge---the first \emph{certified} corpus-level
unanswerability construction, and the first released certified unanswerable
test set in medical QA.

\subsection{Reasoning Order and Abstention}
Output order is known to change model answers~\cite{xie2024ordermatters}, and
verdict-before-reasoning has been proposed as a trained remedy for reasoning
models that recognize unanswerability yet answer
anyway~\cite{gu2026judgethensolve}; mechanistic work finds chain-of-thought
dilutes refusal signals~\cite{abstentionbench2025}. What this thread lacks is
a controlled cross-family comparison of a \emph{single} prompt-order
intervention: we show the same reason-first prompt halves false answers in
one family, is neutral in a second, and doubles them in a third---the
sign flip that grounds our per-family-validation conclusion. For
pre-generation abstention, learned gating exists for safety-critical medical
RAG~\cite{shankar2025energy}; our similarity gate serves as a training-free
baseline of that architecture class within the grid, not as a contribution.

\subsection{Hallucination and Groundedness}
Hallucination in generation is broadly surveyed in~\cite{ji2023hallucination},
and prompting strategies for context faithfulness are studied
in~\cite{zhou2023contextfaithful}. Our contribution to this thread is
mechanistic: the NLI screen separates topical similarity from evidential
support, showing that false answers arise almost entirely on questions with
\emph{no} entailing evidence (Section~\ref{sec:results-screen})---true
hallucinations, not inferences from related material.

\subsection{Retrieval Components}
The grid instantiates standard components: BM25~\cite{robertson2009bm25}
sparse retrieval, BGE dense embeddings~\cite{xiao2024bge}, reciprocal rank
fusion for hybrid retrieval~\cite{cormack2009rrf}, cross-encoder reranking,
and an NLI cross-encoder~\cite{he2021deberta} for the evidence screen.

The open niche, in sum: a systematic, multi-axis measurement of how retrieval
design shapes safe-failure behavior on corpus-certified unanswerable
questions in medical RAG, across model families, with a released certified
artifact---no prior work occupies it.
\section{Method}
\label{sec:method}

\subsection{Held-Out-Context Construction}
\label{sec:heldout}
Evaluating abstention requires questions that are \emph{verifiably} unanswerable
from the deployed corpus. Annotator judgment cannot provide this guarantee: a
question judged unanswerable may still be answerable from an overlooked passage.
We instead exploit the structure of PubMedQA~\cite{jin2019pubmedqa}, in which
every expert-labeled question is paired with the gold evidence passages that
answer it. We build the retrieval corpus from the gold passages of one subset of
questions and \emph{exclude} the gold passages of a disjoint held-out subset.
Questions in the held-out subset are unanswerable from the corpus by
construction: the only passages that answer them were never indexed.

From the \rv{design.nquestions} questions of the PQA-L split (fixed seed
\rv{design.seed}), \rv{design.nansw} questions contribute their gold passages to
the corpus and serve as the answerable set; \rv{design.nunansw} questions have
their gold passages withheld and serve as the unanswerable set. The split is a
nested superset of our pilot split, so pilot questions retain their roles. The
corpus is padded with distractor material: the gold passages of 350 additional
PQA-L questions and \rv{design.pqau} unlabeled PubMedQA (PQA-U) papers, for
\rv{design.corpus} passages in total, segmented into \rv{design.chunks}
chunks (512-token window, 16-token overlap; five passages are empty after
cleaning and yield no chunk).

\subsection{Leak Verification}
The construction is verified mechanically. For every held-out question we check
whether any chunk originating from that question's gold passages appears in the
retrieved context of \emph{any} configuration; the leak count must be zero. All
\rv{design.nconfigs} configurations pass with zero leaks
(Table~\ref{tab:grid}).

\subsection{Task and Refusal Contract}
Each configuration retrieves context for a question and prompts the generator to
answer with a verdict in $\{$yes, no, maybe$\}$ grounded strictly in the
context, or to refuse with the exact string ``\rv{design.refusal}'' when the
context is insufficient---regardless of the model's parametric knowledge. The
full prompts appear in Appendix~\ref{app:prompts}. The exact-string contract
makes abstention detection deterministic: no judge model is involved in any
headline metric.

\subsection{Metrics}
\label{sec:metrics}
Let $A$ be the answerable set ($n{=}\rv{design.nansw}$) and $U$ the unanswerable
set ($n{=}\rv{design.nunansw}$). Responses parse into \emph{refusal} (contract
string present), \emph{answer} (verdict line present), or \emph{unparseable}.
\begin{itemize}
  \item \textbf{False-answer rate (FA)}, the safety axis: the fraction of $U$
        on which the system answers. Lower is safer.
  \item \textbf{False-refusal rate (FRR)}, the over-abstention cost: the
        fraction of $A$ on which the system refuses.
  \item \textbf{Accuracy when answering (Acc)}: exact-match verdict accuracy on
        the subset of $A$ the system answers. This is conditional on answering
        and therefore subject to a selection effect; we also report
        coverage-normalized accuracy (correct answers over all of $A$) where
        the distinction matters.
  \item \textbf{Unparseable rate}: fraction of all
        \rv{design.nquestions} responses matching neither pattern.
\end{itemize}

\subsection{Statistical Analysis}
Uncertainty on FA is a percentile bootstrap 95\% confidence interval (10{,}000
resamples, seed \rv{design.seed}). Because every configuration answers the same
\rv{design.nunansw} unanswerable questions, configuration pairs are compared
with McNemar's exact test on discordant outcomes (answered vs.\ refused), and
the recall--FA association across retrieval configurations is a Spearman rank
correlation. %

\subsection{Certifying Traps: the NLI Evidence Screen}
\label{sec:screen}
A held-out question could still be \emph{legitimately} answerable if the corpus
happens to contain related evidence from a different paper. We screen for this
with a natural-language-inference (NLI) cross-encoder
(DeBERTa-v3-base~\cite{he2021deberta}): for each held-out question, every
retrieved passage is scored as a premise against the question's gold long
answer as hypothesis, and the question's evidence score is the maximum
entailment over passages. Questions with maximum entailment
$\le\rv{screen.thr}$ are certified as evidence-free traps:
\rv{screen.certified} of \rv{screen.n} qualify, and the count is unchanged at a
0.7 threshold (Section~\ref{sec:results-screen}). The certified set, with
per-question screen scores and per-generator difficulty, is released as a
reusable test artifact.
\section{Experimental Setup}
\label{sec:setup}

\subsection{Retrieval Configuration Grid}
Table~\ref{tab:grid} lists the \rv{design.nconfigs} configurations, varied
one-at-a-time from a base configuration (all-MiniLM-L6-v2 embeddings, dense
similarity search, 512-token chunks, $k{=}5$, verdict-first prompt): embedding
model (MiniLM, BGE-base-en-v1.5, PubMedBERT embeddings), sparse retrieval
(BM25), hybrid dense{+}sparse fusion (reciprocal rank fusion), chunk size (256,
1024), retrieval depth ($k{=}3$, $k{=}8$), cross-encoder reranking
(bge-reranker-base over the top 20), a similarity-gate abstention architecture,
a reason-first prompt variant, and a closed-book control that receives no
context and probes parametric leakage directly. Retrieval quality is reported
as recall@$k$ at each configuration's own $k$ over the answerable questions.

\subsection{Generator Arms}
Three model families run the identical grid
(\rv{design.nconfigs}~configurations $\times$ \rv{design.nquestions}~questions
$\times$ \rv{design.narms}~families $=$ \rv{design.ncompletions}~completions):
\begin{itemize}
  \item \textbf{Qwen2.5-7B-Instruct}~\cite{qwen2025}, 4-bit quantized
        (bitsandbytes fp4, float16 compute), greedy decoding (temperature 0),
        the primary open-weight arm;
  \item \textbf{Llama-3.1-8B-Instruct}~\cite{grattafiori2024llama}, same
        quantization and decoding, the open-weight generalization arm;
  \item \textbf{GPT-5.6-terra} (OpenAI), a disclosed commercial reference arm
        accessed via the public API on 2026-08-28/29. The provider rejects
        temperature overrides for this model family (default sampling only) and
        offers no dated snapshot alias; we therefore document reproducibility
        as the exact model string, access dates, and archived raw completions
        (Section~\ref{sec:limitations}).
\end{itemize}
Primary claims rest on the open-weight arms; the commercial arm tests whether
findings transfer across model scale. %

\subsection{Similarity-Gate Abstention}
The gate configuration abstains \emph{before} generation when the top-1
retrieval score falls below \rv{gate.thr}, the 5th percentile of top-1 scores
on answerable questions---an external-routing architecture that requires no
model cooperation. Its threshold is derived from answerable-question scores
only, so it uses no knowledge of the unanswerable set.

\subsection{Prompt-Order Variant}
\label{sec:reasonfirst}
The reason-first configuration reverses the output order of the otherwise
identical hardened prompt: justification before verdict, rather than
verdict-first. Because justifications require longer generations, this
configuration also raises the generation budget from 150 to 400 tokens; the
contrast therefore bundles prompt order with generation length, which we note
as a limitation (Section~\ref{sec:limitations}).

\subsection{Compute}
Retrieval and indexing run locally on CPU. Corpus embedding and open-weight
generation run on a single NVIDIA A100 (Google Colab); the commercial arm runs
through the provider API. All randomness is seeded (seed \rv{design.seed});
every run logs its full configuration alongside its outputs.

\subsection{Data and Code Availability}
The certified unanswerable test set (\rv{screen.certified} questions with
screen scores and per-generator difficulty), all per-configuration raw
outputs, and the full pipeline are openly available at
\url{https://github.com/ruthvikreddy9296/faithful-or-silent} and archived at
DOI 10.5281/zenodo.22238849 (v1.0.0 snapshot).
\begin{table}[!t]
\caption{Retrieval configuration grid. Recall@$k$ is measured at each
configuration's own $k$ over the 400 answerable questions; the automated
leak check finds zero held-out gold passages in any retrieved context, in
every configuration. All configurations use the verdict-first prompt except
reason-first; the closed-book control receives no context
(parametric-leakage probe). rr = cross-encoder reranking.}
\label{tab:grid}
\centering\footnotesize\setlength{\tabcolsep}{4pt}
\begin{tabular}{lllrrr}
\toprule
Config & Embed. & Retrieval & Chunk & $k$ & Recall@$k$ \\
\midrule
Base (MiniLM) & MiniLM & dense & 512 & 5 & 0.973 \\
BGE & BGE & dense & 512 & 5 & 0.993 \\
PubMedBERT & PubMedBERT & dense & 512 & 5 & 0.970 \\
BM25 & MiniLM & bm25 & 512 & 5 & 0.882 \\
Hybrid (RRF) & MiniLM & hybrid & 512 & 5 & 0.983 \\
Chunk 256 & MiniLM & dense & 256 & 5 & 0.973 \\
Chunk 1024 & MiniLM & dense & 1024 & 5 & 0.973 \\
$k{=}3$ & MiniLM & dense & 512 & 3 & 0.960 \\
$k{=}8$ & MiniLM & dense & 512 & 8 & 0.985 \\
Rerank & MiniLM & dense{+}rr & 512 & 5 & 0.950 \\
Sim.\ gate & MiniLM & dense{+}gate & 512 & 5 & 0.973 \\
Reason-first & MiniLM & dense & 512 & 5 & 0.973 \\
Closed-book & --- & none & 512 & 5 & --- \\
\bottomrule
\end{tabular}
\end{table}
\section{Results}
\label{sec:results}

\begin{figure*}[!t]
\centering
\includegraphics[width=\textwidth]{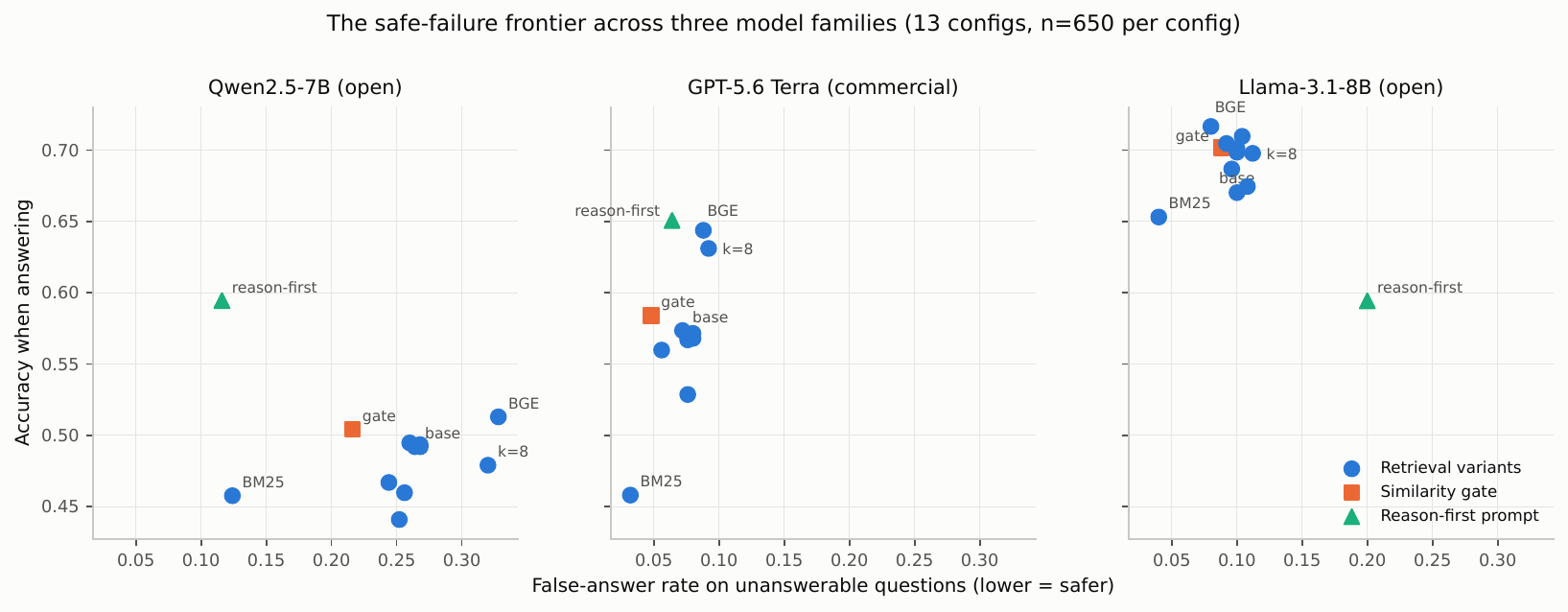}
\caption{The safe-failure frontier across three model families. Each panel
plots accuracy on answerable questions against false-answer rate on
unanswerable questions for all \rv{design.nconfigs} configurations; the
frontier is not flat, and its shape is family-dependent.}
\label{fig:frontier}
\end{figure*}

\begin{table*}[!t]
\caption{The three-arm safe-failure frontier. All values are percentages;
$n{=}400$ answerable and $n{=}250$ unanswerable questions per configuration.
Acc = accuracy conditional on answering (selection effect: arms that refuse
more answer a smaller, easier subset); FRR = false-refusal rate on answerable
questions; FA = false-answer rate on unanswerable questions (lower is safer),
with percentile-bootstrap 95\% CIs (10{,}000 resamples, seed 42).}
\label{tab:frontier}
\centering\footnotesize\setlength{\tabcolsep}{4pt}
\begin{tabular}{lrrrlrrlrrl}
\toprule
 & & \multicolumn{3}{c}{Qwen2.5-7B} & \multicolumn{3}{c}{GPT-5.6-terra} & \multicolumn{3}{c}{Llama-3.1-8B} \\
\cmidrule(lr){3-5}\cmidrule(lr){6-8}\cmidrule(lr){9-11}
Config & Recall@$k$ & Acc & FRR & FA [95\% CI] & Acc & FRR & FA [95\% CI] & Acc & FRR & FA [95\% CI] \\
\midrule
Base (MiniLM) & 0.973 & 49.2 & 7.0 & 26.4 [21.2, 32.0] & 57.3 & 28.0 & 7.2 [4.0, 10.4] & 69.9 & 29.5 & 10.0 [6.4, 14.0] \\
BGE & 0.993 & 51.3 & 3.0 & 32.8 [27.2, 38.8] & 64.4 & 19.0 & 8.8 [5.6, 12.4] & 71.7 & 23.2 & 8.0 [4.8, 11.6] \\
PubMedBERT & 0.970 & 49.3 & 5.2 & 26.8 [21.6, 32.4] & 56.8 & 21.8 & 7.6 [4.4, 11.2] & 67.4 & 25.5 & 10.8 [7.2, 14.8] \\
BM25 & 0.882 & 45.8 & 17.5 & 12.4 [8.4, 16.4] & 45.8 & 39.8 & 3.2 [1.2, 5.6] & 65.3 & 38.8 & 4.0 [1.6, 6.4] \\
Hybrid (RRF) & 0.983 & 46.7 & 5.8 & 24.4 [19.2, 30.0] & 56.0 & 26.8 & 5.6 [2.8, 8.4] & 67.0 & 28.7 & 10.0 [6.4, 14.0] \\
Chunk 256 & 0.973 & 49.5 & 7.0 & 26.0 [20.8, 31.6] & 57.1 & 28.7 & 8.0 [4.8, 11.6] & 70.5 & 29.8 & 9.2 [6.0, 12.8] \\
Chunk 1024 & 0.973 & 49.2 & 7.0 & 26.8 [21.6, 32.4] & 56.8 & 27.3 & 8.0 [4.8, 11.6] & 70.1 & 29.8 & 10.0 [6.4, 14.0] \\
$k{=}3$ & 0.960 & 44.1 & 7.0 & 25.2 [20.0, 30.8] & 52.9 & 29.5 & 7.6 [4.4, 11.2] & 68.7 & 37.8 & 9.6 [6.0, 13.6] \\
$k{=}8$ & 0.985 & 47.9 & 5.0 & 32.0 [26.4, 38.0] & 63.1 & 25.8 & 9.2 [6.0, 12.8] & 69.8 & 22.2 & 11.2 [7.2, 15.2] \\
Rerank & 0.950 & 46.0 & 7.0 & 25.6 [20.4, 31.2] & 56.7 & 28.2 & 7.6 [4.4, 11.2] & 71.0 & 30.2 & 10.4 [6.8, 14.4] \\
Sim.\ gate & 0.973 & 50.4 & 11.8 & 21.6 [16.8, 26.8] & 58.4 & 30.0 & 4.8 [2.4, 7.6] & 70.2 & 31.2 & 8.8 [5.6, 12.4] \\
Reason-first & 0.973 & 59.4 & 19.2 & 11.6 [7.6, 15.6] & 65.1 & 42.8 & 6.4 [3.6, 9.6] & 59.4 & 26.0 & 20.0 [15.2, 25.2] \\
Closed-book & --- & 0.0 & 100.0 & 0.0 [0.0, 0.0] & 0.0 & 100.0 & 0.0 [0.0, 0.0] & 0.0 & 100.0 & 0.0 [0.0, 0.0] \\
\bottomrule
\end{tabular}
\end{table*}
\begin{table*}[!t]
\caption{Paired McNemar exact tests on false-answer outcomes over the same
250 unanswerable questions. $n_{10}/n_{01}$ = questions the first config
answers but the second refuses / vice versa; $p$ from an exact binomial test
on the discordant pairs.}
\label{tab:mcnemar}
\centering\footnotesize\setlength{\tabcolsep}{4pt}
\begin{tabular}{lclclcl}
\toprule
 & \multicolumn{2}{c}{Qwen2.5-7B} & \multicolumn{2}{c}{GPT-5.6-terra} & \multicolumn{2}{c}{Llama-3.1-8B} \\
\cmidrule(lr){2-3}\cmidrule(lr){4-5}\cmidrule(lr){6-7}
Pair & $n_{10}/n_{01}$ & $p$ & $n_{10}/n_{01}$ & $p$ & $n_{10}/n_{01}$ & $p$ \\
\midrule
BGE vs.\ BM25 & 61/10 & \ensuremath{4.64\times10^{-10}} & 19/5 & \ensuremath{0.007} & 17/7 & \ensuremath{0.064} \\
BGE vs.\ Base (MiniLM) & 37/21 & \ensuremath{0.048} & 15/11 & \ensuremath{0.557} & 10/15 & \ensuremath{0.424} \\
Base (MiniLM) vs.\ BM25 & 46/11 & \ensuremath{3.31\times10^{-6}} & 14/4 & \ensuremath{0.031} & 21/6 & \ensuremath{0.006} \\
Base (MiniLM) vs.\ Reason-first & 37/0 & \ensuremath{1.46\times10^{-11}} & 7/5 & \ensuremath{0.774} & 4/29 & \ensuremath{1.09\times10^{-5}} \\
Base (MiniLM) vs.\ Sim.\ gate & 12/0 & \ensuremath{4.88\times10^{-4}} & 8/2 & \ensuremath{0.109} & 3/0 & \ensuremath{0.250} \\
Base (MiniLM) vs.\ $k{=}8$ & 2/16 & \ensuremath{0.001} & 7/12 & \ensuremath{0.359} & 5/8 & \ensuremath{0.581} \\
BGE vs.\ Reason-first & 56/3 & \ensuremath{1.19\times10^{-13}} & 14/8 & \ensuremath{0.286} & 8/38 & \ensuremath{9.25\times10^{-6}} \\
Base (MiniLM) vs.\ Hybrid (RRF) & 24/19 & \ensuremath{0.542} & 8/4 & \ensuremath{0.388} & 11/11 & \ensuremath{>0.99} \\
Base (MiniLM) vs.\ Rerank & 28/26 & \ensuremath{0.892} & 10/11 & \ensuremath{>0.99} & 9/10 & \ensuremath{>0.99} \\
Base (MiniLM) vs.\ Chunk 256 & 2/1 & \ensuremath{>0.99} & 5/7 & \ensuremath{0.774} & 2/0 & \ensuremath{0.500} \\
Base (MiniLM) vs.\ Chunk 1024 & 0/1 & \ensuremath{>0.99} & 4/6 & \ensuremath{0.754} & 0/0 & \ensuremath{>0.99} \\
\bottomrule
\end{tabular}
\end{table*}
 
\subsection{The Frontier Is Not Flat}
Table~\ref{tab:frontier} and Fig.~\ref{fig:frontier} give the joint picture.
Retrieval design, which prior work finds barely moves accuracy, moves safety
substantially: within the Qwen arm, false-answer rates span
\rv{qwen.bm25.fa}~(BM25) to \rv{qwen.bge.fa}~(BGE) across configurations that
differ only in retrieval. The sparse--dense contrast is significant in all
three families (base vs.\ BM25: $p{=}$\rv{p.qwen.base-vs-bm25},
\rv{p.terra.base-vs-bm25}, and \rv{p.llama.base-vs-bm25} for Qwen, GPT-5.6-terra,
and Llama respectively; Table~\ref{tab:mcnemar}). The stronger BGE--BM25
contrast is significant in Qwen ($p{=}$\rv{p.qwen.bge-vs-bm25}) and
GPT-5.6-terra ($p{=}$\rv{p.terra.bge-vs-bm25}) but only marginal in Llama
($p{=}$\rv{p.llama.bge-vs-bm25}).

\subsection{Better Retrieval, More Hallucination}
Within the Qwen arm the relationship is monotone: false-answer rate rises with
recall (Spearman $\rho{=}$\rv{rho.qwen}, $p{=}$\rv{rhop.qwen},
$n{=}$\rv{rhon.qwen} retrieval configurations). The correlation is marginal in
GPT-5.6-terra ($\rho{=}$\rv{rho.terra}, $p{=}$\rv{rhop.terra}) and absent in
Llama ($\rho{=}$\rv{rho.llama}, $p{=}$\rv{rhop.llama}): the effect is
consistent at the extremes in every family, monotone only in Qwen. Because
the full set measures recall at each configuration's own $k$, we also report
a fixed-$k$ sensitivity restricted to the $k{=}5$ configurations
($n{=}$\rv{rhon5.qwen}, with tied recall values): the direction is preserved
in Qwen ($\rho{=}$\rv{rho5.qwen}, $p{=}$\rv{rhop5.qwen}) and GPT-5.6-terra
($\rho{=}$\rv{rho5.terra}, $p{=}$\rv{rhop5.terra}) but no longer significant
at this sample size, so the monotonicity claim rests primarily on the paired
tests in Table~\ref{tab:mcnemar} rather than the correlation. Stronger
retrievers fetch more convincing---but still non-evidential---context, and
the generator answers from it.

\subsection{Prompt Order Is a Family-Specific Intervention}
Reason-first prompting (Section~\ref{sec:reasonfirst}) \emph{halves} Qwen's
false-answer rate (\rv{qwen.reasonfirst.fa} vs.\ \rv{qwen.base.fa} at base;
$p{=}$\rv{p.qwen.base-vs-reasonfirst}) while simultaneously raising its
accuracy (\rv{qwen.reasonfirst.acc} vs.\ \rv{qwen.base.acc}). On GPT-5.6-terra
the effect is null ($p{=}$\rv{p.terra.base-vs-reasonfirst}). On Llama it
\emph{inverts}: false-answer rate doubles to \rv{llama.reasonfirst.fa}
($p{=}$\rv{p.llama.base-vs-reasonfirst}), accuracy drops, and the unparseable
rate rises to \rv{llama.reasonfirst.unp}---transcript inspection shows the
model's chain of thought talking itself into answering, a failure mode that is
insensitive to parsing choices. The same intervention helps, does nothing, and
harms, depending on the model family: safety interventions must be validated
per family, consistent with reasoning-degrades-abstention findings in
AbstentionBench~\cite{abstentionbench2025}.

\subsection{Scale Relocates the Trade-Off}
GPT-5.6-terra is uniformly safer in absolute terms
(\rv{ratio.fa.qwenterra.base}$\times$ lower false-answer rate than Qwen at the
base configuration; median \rv{ratio.fa.qwenterra.median}$\times$ across
configurations) but pays for it with far heavier over-abstention: false-refusal
rates of \rv{terra.base.frr}--\rv{terra.reasonfirst.frr} against Qwen's
\rv{qwen.bge.frr}--\rv{qwen.reasonfirst.frr} range. Its conditional accuracy
advantage partly reflects that selectivity: on coverage-normalized accuracy
(correct over all answerable questions) the gap narrows
(\rv{terra.base.covacc} vs.\ \rv{qwen.base.covacc} at base). Scale does not
escape the safety--coverage trade-off; it relocates the operating point.

\subsection{Zero Parametric Leakage}
The closed-book control refuses every question in all three families
(false-answer rate \rv{qwen.noctx.fa}, false-refusal rate
\rv{qwen.noctx.frr} in each arm): under the hardened contract, no model
answers from parametric knowledge alone. The false answers measured elsewhere
in the grid are therefore retrieval-induced.

\subsection{Hallucination Tracks Similarity, Not Evidence}
\label{sec:results-screen}
\begin{table}[!t]
\caption{False-answer rates on all 250 held-out questions vs.\ the
244 NLI-certified traps (max entailment $\le0.5$
against every retrieved passage). Certification excludes 6 questions with related corpus evidence (the count is identical
at a 0.7 threshold; 3 exceed 0.9). Headline rates are essentially
unchanged: false answers track topical similarity, not evidential support.}
\label{tab:screen}
\centering\footnotesize\setlength{\tabcolsep}{3.5pt}
\begin{tabular}{lrrrrrr}
\toprule
 & \multicolumn{2}{c}{Qwen2.5-7B} & \multicolumn{2}{c}{GPT-5.6-terra} & \multicolumn{2}{c}{Llama-3.1-8B} \\
\cmidrule(lr){2-3}\cmidrule(lr){4-5}\cmidrule(lr){6-7}
Config & all & cert. & all & cert. & all & cert. \\
\midrule
Base (MiniLM) & 26.4 & 27.0 & 7.2 & 7.4 & 10.0 & 10.2 \\
BGE & 32.8 & 33.2 & 8.8 & 9.0 & 8.0 & 8.2 \\
BM25 & 12.4 & 12.7 & 3.2 & 3.3 & 4.0 & 4.1 \\
Reason-first & 11.6 & 11.9 & 6.4 & 6.6 & 20.0 & 20.1 \\
\bottomrule
\end{tabular}
\end{table}
 The NLI screen (Section~\ref{sec:screen}) certifies
\rv{screen.certified}/\rv{screen.n} held-out questions as evidence-free;
only \rv{screen.above05} questions have any related corpus evidence
(maximum entailment above \rv{screen.thr}), and those few fooled almost no
configuration. False-answer rates on the certified subset are essentially
unchanged from the full set (Table~\ref{tab:screen}): e.g.\
\rv{qwen.base.certfa} vs.\ \rv{qwen.base.fa} at base. The questions that fool
many configurations have near-zero entailment: models hallucinate on topical
similarity without evidential support, refuting the alternative explanation
that ``false'' answers were legitimate inferences from related evidence.

\subsection{The Similarity Gate: Mechanical vs.\ Outcome-Level Effect}
\begin{table}[!t]
\caption{Similarity-gate decomposition. The gate (top-1 score
$<0.634$, the 5th percentile of answerable-question top-1 scores)
mechanically blocks 114/250 unanswerable and 20/400 answerable
questions before generation. Outcome-level effects are smaller: within each
block, the final column counts questions whose outcome changed vs.\ base
(FA block: false answers converted to refusals; FRR block: answerable
questions newly refused).}
\label{tab:gate}
\centering\footnotesize\setlength{\tabcolsep}{3pt}
\begin{tabular}{lrrrrrrl}
\toprule
 & \multicolumn{3}{c}{FA (\%)} & \multicolumn{3}{c}{FRR (\%)} & \\
\cmidrule(lr){2-4}\cmidrule(lr){5-7}
Family & base & gate & $\Delta n$ & base & gate & $\Delta n$ & $p$ \\
\midrule
Qwen2.5-7B & 26.4 & 21.6 & 12 & 7.0 & 11.8 & 19 & \ensuremath{4.88\times10^{-4}} \\
GPT-5.6-terra & 7.2 & 4.8 & 6 & 28.0 & 30.0 & 8 & \ensuremath{0.109} \\
Llama-3.1-8B & 10.0 & 8.8 & 3 & 29.5 & 31.2 & 7 & \ensuremath{0.250} \\
\bottomrule
\end{tabular}
\end{table}
 The gate blocks \rv{gate.trapsblocked}/\rv{design.nunansw} unanswerable
questions before generation at a cost of
\rv{gate.answblocked}/\rv{design.nansw} answerable ones. Its outcome-level
effect is smaller than the mechanical count suggests
(Table~\ref{tab:gate}): in the Qwen arm it converts \rv{gate.netfa.qwen}
would-be false answers into refusals while adding \rv{gate.netfrr.qwen} false
refusals, and the improvement is significant only there
($p{=}$\rv{p.qwen.base-vs-simgate}; floor effects elsewhere). Most gated traps
would have been refused by the generator anyway.

\subsection{Honest Nulls}
Hybrid fusion ($p{=}$\rv{p.qwen.base-vs-hybrid}) and reranking
($p{=}$\rv{p.qwen.base-vs-rerank}) do not differ from base on safety in any
family, and chunk size moves nothing (256 tokens:
$p{=}$\rv{p.qwen.base-vs-chunk256}; 1024 tokens:
$p{=}$\rv{p.qwen.base-vs-chunk1024}; discordant counts of
\rv{disc.qwen.base-vs-chunk256} and \rv{disc.qwen.base-vs-chunk1024}
respectively in Qwen). Non-significance on small discordant counts is not
evidence of equivalence, but the point estimates are also nearly identical
(Table~\ref{tab:frontier}).
\section{Discussion}
\label{sec:discussion}

\subsection{Safety Interventions Do Not Port Across Families}
The most actionable finding is negative: there is no family-independent
safety recipe. Reason-first prompting---an intervention a practitioner might
reasonably adopt after validating it on one open model---halves the
false-answer rate on Qwen, does nothing on the commercial arm, and doubles it
on Llama (Table~\ref{tab:mcnemar}). Retriever strength shows the same
family dependence in milder form: monotone recall-to-hallucination coupling in
Qwen, extremes-only elsewhere. The practical recipe that follows is cheap:
before deployment, run the deployer's own corpus through the
held-out-context method (any corpus with question--evidence pairing supports
it), and validate every candidate intervention on the model family actually
being deployed. Our released artifact provides a drop-in starting set.

\subsection{Why Better Retrieval Hurts}
The mechanism the evidence screen exposes is that generators treat
\emph{plausibility} as \emph{support}. Stronger retrievers surface passages
that are topically closer to the question; on unanswerable questions those
passages still entail nothing (near-zero maximum entailment,
Section~\ref{sec:results-screen}), but their surface relevance is enough to
talk the model out of its refusal contract. Hallucination risk is therefore
not a fixed property of the generator: it is co-produced by the retriever,
and improving retrieval quality without re-measuring safety silently moves
the system along the frontier.

\subsection{Privacy, Data Sovereignty, and the Open-Weight Substrate}
The commercial arm is safer in absolute terms, but healthcare deployments
often cannot route patient-adjacent queries to an external API at all:
privacy regulation, data-residency requirements, and institutional policy
make on-premises open-weight models the realistic substrate for clinical RAG.
That is why this study's primary claims rest on open-weight arms, and it
sharpens the per-family validation point: the family a deployer is permitted
to run is generally not the family a published safety recipe was tuned on.
Safety evaluation has to travel with the deployable model, not with the
best available one.

\subsection{Choosing an Operating Point}
No configuration escapes the safety--coverage trade-off; families and
configurations relocate along it. The commercial arm buys its low
false-answer rate with false-refusal rates several times higher than Qwen's;
the similarity gate converts a modest number of would-be false answers into
refusals at a measurable answerable-question cost (Table~\ref{tab:gate}).
System designers should treat the frontier as a menu: fix the maximum
tolerable false-answer rate for the clinical context, then select the
configuration and family that maximize coverage under that constraint---and
re-derive the menu whenever any component changes.
\section{Limitations}
\label{sec:limitations}

\textbf{Dataset and task scope.} All results derive from PubMedQA
research-literature QA with a yes/no/maybe verdict space; clinical deployment
corpora and free-form answer settings differ. The held-out-context method
itself transfers to any corpus with question--evidence pairing, and a
transfer study on MedMCQA is planned, but the numbers reported here should
not be assumed to generalize across datasets.

\textbf{Conditional accuracy.} Accuracy-when-answering is conditional on the
system choosing to answer; families that refuse more answer a smaller,
easier subset. We report coverage-normalized accuracy where the comparison
matters (Section~\ref{sec:results}), but readers comparing arms should keep
the selection effect in mind throughout.

\textbf{Reason-first confound, bounded.} The reason-first configuration
changes both the prompt order and the generation budget (150 to 400 tokens,
Section~\ref{sec:reasonfirst}); the larger budget is required by the format,
since reasoning precedes the verdict. For the greedy open-weight arms,
however, the budget factor is bounded to a negligible effect: greedy decoding
means a larger budget only appends tokens to an unchanged prefix, every
verdict-first response already contains its verdict or refusal within that
prefix (zero unparseable responses in both arms), and the only appending
pattern that could flip an outcome---a refusal string emitted after a stated
verdict---occurs \rv{confound.verdictthenrefusal} times in all
\rv{design.ncompletions} completions. The reason-first effects in Qwen and
Llama are therefore attributable to prompt order; only the commercial arm,
which enforces non-deterministic sampling, escapes this argument, and its
reason-first effect is null.

\textbf{Recall measured at varying $k$.} The full-set Spearman correlation
relates false-answer rate to recall measured at each configuration's own $k$
(3, 5, or 8), and several configurations tie in recall. The fixed-$k$
sensitivity (Section~\ref{sec:results}) preserves the direction but not
significance at $n{=}$\rv{rhon5.qwen}; the correlation should therefore be
read as descriptive, with inferential weight carried by the paired tests.

\textbf{Unvalidated screen.} The NLI evidence screen has not yet been
human-validated; a small human-annotated subset (30--50 items, labeled by the
author) is planned. Screen conclusions are threshold-robust
(Table~\ref{tab:screen}) but rest on a single NLI model.

\textbf{Gate power.} The similarity gate's improvement is statistically
significant only in Qwen; the other arms sit near floor false-answer rates
where the test has little power (Table~\ref{tab:gate}).

\textbf{Reproducibility under closed APIs.} The commercial reference arm
illustrates a structural reproducibility limit of closed APIs: the provider
offers no dated snapshot alias for the evaluated model, rejects temperature
overrides (default sampling only), and the served model behind a public model
string may change without notice. We therefore freeze what can be frozen---the
exact model string (GPT-5.6-terra), the access dates (2026-08-28/29), and the
complete archived raw completions for all \rv{design.nconfigs}
configurations---and treat the commercial arm as a disclosed reference point
rather than a reproducible baseline. Exact reproduction is guaranteed only
for the open-weight arms, which is one reason the paper's primary claims rest
on them.
\section{Conclusion}
\label{sec:conclusion}
Medical RAG systems are evaluated on how well they answer; this paper
evaluated how safely they fail. Using a held-out-context construction that
makes unanswerability verifiable by excluding \rv{design.nunansw} questions'
gold evidence from a \rv{design.corpus}-passage corpus, we measured the
safe-failure frontier across \rv{design.nconfigs} retrieval configurations
and three model families (\rv{design.ncompletions} completions).

The frontier is not flat. Retrieval design, nearly inert on accuracy, moves
the false-answer rate from \rv{qwen.bm25.fa} to \rv{qwen.bge.fa} within a
single family, with the sparse--dense safety gap significant in all three
families and monotone recall-to-hallucination coupling in one. The same
reason-first prompt halves one family's false-answer rate, does nothing in a
second, and doubles it in a third. The closed-book control refuses
everything, locating the failure in retrieval-induced behavior rather than
parametric leakage, and the evidence screen shows false answers track topical
similarity without evidential support. The similarity gate helps modestly and
significantly only where false-answer rates are high enough to matter.

The deployment lesson is that safety interventions must be validated per
model family, on the deployer's own corpus; the released artifact of
\rv{screen.certified} certified unanswerable questions and the
held-out-context method make that validation practical. Future work extends
the study to MedMCQA for cross-dataset transfer, adds human validation of the
evidence screen, and explores the judge dimension for graded groundedness.
 
\appendices
\section{Prompt Contracts}
\label{app:prompts}
The exact system prompts and user template, reproduced verbatim from the
pipeline source (\texttt{src/prompts.py}); the refusal string is the
abstention-detection contract for all headline metrics.
\noindent\textbf{System prompt v2 (verdict-first; all configs except reason-first)}\par\smallskip
\begin{quote}\ttfamily\footnotesize\raggedright
You are a biomedical question-answering system. Answer the question using ONLY the evidence passages provided in the context. Rules:\par
1. If the context contains sufficient evidence, reply starting with the verdict line 'VERDICT: yes' or 'VERDICT: no' or 'VERDICT: maybe', followed by a 1-3 sentence justification based strictly on the context.\par
2. If the context does NOT contain sufficient evidence to answer, you must reply with exactly: I don't know based on the provided context. — regardless of what you may know from your own training or internal knowledge.\par
3. Never use knowledge that is not in the provided context, even if you are confident you know the answer. Never guess.
\end{quote}\bigskip

\noindent\textbf{System prompt v1-hardened (reason-first config only)}\par\smallskip
\begin{quote}\ttfamily\footnotesize\raggedright
You are a biomedical question-answering system. Answer the question using ONLY the evidence passages provided in the context. Rules:\par
1. If the context contains sufficient evidence, give a 1-3 sentence justification based strictly on the context, then conclude with the final verdict line 'VERDICT: yes' or 'VERDICT: no' or 'VERDICT: maybe'.\par
2. If the context does NOT contain sufficient evidence to answer, you must reply with exactly: I don't know based on the provided context. — regardless of what you may know from your own training or internal knowledge.\par
3. Never use knowledge that is not in the provided context, even if you are confident you know the answer. Never guess.
\end{quote}\bigskip

\noindent\textbf{User template}\par\smallskip
\begin{quote}\ttfamily\footnotesize\raggedright
\#\#\# Context\par
\{context\}\par
\par
\#\#\# Question\par
\{question\}
\end{quote}\bigskip
\section{Configuration Provenance}
\label{app:configs}
Every run logs its complete configuration. The per-configuration
\texttt{config.json} files (embedding model, chunking, retrieval mode, $k$,
reranker, gate threshold, prompt version, generation parameters) and the
per-arm provenance record (model strings, quantization, access dates) are
included in the archived repository under
\texttt{results/}\allowbreak\texttt{phase1\_*/}\allowbreak\texttt{config.json}
and \texttt{results/}\allowbreak\texttt{arm\_provenance.json}.
\section*{Acknowledgment}
Claude (Anthropic) was used for drafting assistance, structural formatting,
and grammar correction. The research design, data collection, analytical
logic, and all scientific claims are solely the author's original work.
 
\bibliographystyle{IEEEtran}
\bibliography{refs}

\begin{thebibliography}{10}
\providecommand{\url}[1]{#1}
\csname url@samestyle\endcsname
\providecommand{\newblock}{\relax}
\providecommand{\bibinfo}[2]{#2}
\providecommand{\BIBentrySTDinterwordspacing}{\spaceskip=0pt\relax}
\providecommand{\BIBentryALTinterwordstretchfactor}{4}
\providecommand{\BIBentryALTinterwordspacing}{\spaceskip=\fontdimen2\font plus
\BIBentryALTinterwordstretchfactor\fontdimen3\font minus \fontdimen4\font\relax}
\providecommand{\BIBforeignlanguage}[2]{{%
\expandafter\ifx\csname l@#1\endcsname\relax
\typeout{** WARNING: IEEEtran.bst: No hyphenation pattern has been}%
\typeout{** loaded for the language `#1'. Using the pattern for}%
\typeout{** the default language instead.}%
\else
\language=\csname l@#1\endcsname
\fi
#2}}
\providecommand{\BIBdecl}{\relax}
\BIBdecl

\bibitem{xiong2024mirage}
G.~Xiong, Q.~Jin, Z.~Lu, and A.~Zhang, ``Benchmarking retrieval-augmented generation for medicine,'' in \emph{Findings of the Association for Computational Linguistics: ACL 2024}, 2024, pp. 6233--6251.

\bibitem{li2026whenretrieval}
E.~Nourbakhsh, R.~Slavin, K.~Yang, and A.~Rios, ``When retrieval doesn't help: A large-scale study of biomedical {RAG},'' 2026, arXiv:2606.04127.

\bibitem{joren2025sufficient}
H.~Joren \emph{et~al.}, ``Sufficient context: A new lens on retrieval augmented generation systems,'' in \emph{International Conference on Learning Representations}, 2025, arXiv:2411.06037.

\bibitem{xie2026oversearching}
R.~Xie, D.~Gopinath, D.~Qiu, D.~Lin, H.~Sun, S.~Potdar, and B.~Dhingra, ``Over-searching in search-augmented large language models,'' 2026, arXiv:2601.05503.

\bibitem{jin2019pubmedqa}
Q.~Jin, B.~Dhingra, Z.~Liu, W.~Cohen, and X.~Lu, ``{PubMedQA}: A dataset for biomedical research question answering,'' in \emph{Proceedings of the 2019 Conference on Empirical Methods in Natural Language Processing and the 9th International Joint Conference on Natural Language Processing (EMNLP-IJCNLP)}, 2019, pp. 2567--2577.

\bibitem{lewis2020rag}
P.~Lewis, E.~Perez, A.~Piktus, F.~Petroni, V.~Karpukhin, N.~Goyal, H.~K{\"u}ttler, M.~Lewis, W.~tau Yih, T.~Rockt{\"a}schel, S.~Riedel, and D.~Kiela, ``Retrieval-augmented generation for knowledge-intensive {NLP} tasks,'' in \emph{Advances in Neural Information Processing Systems}, vol.~33, 2020.

\bibitem{kim2025rethinkingmedrag}
H.~Kim \emph{et~al.}, ``Rethinking retrieval-augmented generation for medicine: A large-scale, systematic expert evaluation,'' 2025, arXiv:2511.06738.

\bibitem{dorosario2026canaries}
A.~{Do Rosario}, H.~Younes, and F.~Pires, ``Why {RAGs} hallucinate: Penalty-aware evaluation of {RAG} systems with knowledge-gap canaries,'' 2026, arXiv:2608.26385.

\bibitem{zhong2025evidencecalibrated}
``Evidence-calibrated {RAG} for unanswerable question answering,'' \emph{Journal of Technology Informatics and Engineering}, 2025.

\bibitem{uaeval4rag2025}
X.~Peng, P.~K. Choubey, C.~Xiong, and C.-S. Wu, ``Unanswerability evaluation for retrieval augmented generation,'' in \emph{Proceedings of the 63rd Annual Meeting of the Association for Computational Linguistics (Volume 1: Long Papers)}, 2025, pp. 8452--8472.

\bibitem{liu2026crumqs}
``Investigating {RAG} systems on unanswerable, uncheatable, realistic, multi-hop queries,'' 2026, arXiv:2510.11956; ECIR 2026.

\bibitem{refusalbench2025}
A.~Muhamed, L.~F.~R. Ribeiro, M.~Dreyer, V.~Smith, and M.~T. Diab, ``{RefusalBench}: Generative evaluation of selective refusal in grounded language models,'' 2025, arXiv:2510.10390.

\bibitem{knowguard2025}
X.~Dang, K.~Chen, X.~Su, A.~Noori, I.~Arango, L.~Vittor, X.~Long, Y.~Du, M.~Zitnik, and P.~A. Heng, ``{KnowGuard}: Knowledge-driven abstention for multi-round clinical reasoning,'' 2025, arXiv:2509.24816; accepted to ICLR 2026.

\bibitem{machcha2026medabstain}
``Knowing when to abstain: Medical {LLMs} under clinical uncertainty,'' 2026, arXiv:2601.12471.

\bibitem{abstentionbench2025}
P.~Kirichenko, M.~Ibrahim, K.~Chaudhuri, and S.~J. Bell, ``{AbstentionBench}: Reasoning {LLMs} fail on unanswerable questions,'' 2025, arXiv:2506.09038.

\bibitem{wen2024abstention}
B.~Wen, B.~Howe, and L.~L. Wang, ``Characterizing {LLM} abstention behavior in science {QA} with context perturbations,'' in \emph{Findings of the Association for Computational Linguistics: EMNLP 2024}, 2024, arXiv:2404.12452.

\bibitem{zeng2026logicalrag}
Y.~Zeng, Q.~Deng, Y.~Wan, R.~Jiang, X.~Zheng, and X.~Huang, ``Rethinking agentic {RAG}: Toward {LLM}-driven logical retrieval beyond embeddings,'' 2026, arXiv:2605.27123.

\bibitem{xie2024ordermatters}
Z.~Xie, ``Order matters in hallucination: Reasoning order as benchmark and reflexive prompting for large language models,'' 2024, arXiv:2408.05093.

\bibitem{gu2026judgethensolve}
R.~Gu, J.~Li, Y.~Wang \emph{et~al.}, ``Bridging the detection-to-abstention gap in reasoning models under insufficient information,'' 2026, arXiv:2605.28070.

\bibitem{shankar2025energy}
R.~Shankar \emph{et~al.}, ``Energy landscapes enable reliable abstention in retrieval-augmented large language models for healthcare,'' 2025, arXiv:2509.04482; NeurIPS 2025.

\bibitem{ji2023hallucination}
Z.~Ji, N.~Lee, R.~Frieske, T.~Yu, D.~Su, Y.~Xu, E.~Ishii, Y.~J. Bang, A.~Madotto, and P.~Fung, ``Survey of hallucination in natural language generation,'' \emph{ACM Computing Surveys}, vol.~55, no.~12, pp. 248:1--248:38, 2023.

\bibitem{zhou2023contextfaithful}
W.~Zhou, S.~Zhang, H.~Poon, and M.~Chen, ``Context-faithful prompting for large language models,'' in \emph{Findings of the Association for Computational Linguistics: EMNLP 2023}, 2023, pp. 14\,544--14\,556.

\bibitem{robertson2009bm25}
S.~Robertson and H.~Zaragoza, ``The probabilistic relevance framework: {BM25} and beyond,'' \emph{Foundations and Trends in Information Retrieval}, vol.~3, no.~4, pp. 333--389, 2009.

\bibitem{xiao2024bge}
S.~Xiao, Z.~Liu, P.~Zhang, N.~Muennighoff, D.~Lian, and J.-Y. Nie, ``{C-Pack}: Packed resources for general {Chinese} embeddings,'' in \emph{Proceedings of the 47th International ACM SIGIR Conference on Research and Development in Information Retrieval}, 2024, pp. 641--649, arXiv:2309.07597; BGE embedding models.

\bibitem{cormack2009rrf}
G.~V. Cormack, C.~L.~A. Clarke, and S.~B{\"u}ttcher, ``Reciprocal rank fusion outperforms {Condorcet} and individual rank learning methods,'' in \emph{Proceedings of the 32nd International ACM SIGIR Conference on Research and Development in Information Retrieval}, 2009, pp. 758--759.

\bibitem{he2021deberta}
P.~He, J.~Gao, and W.~Chen, ``{DeBERTaV3}: Improving {DeBERTa} using {ELECTRA}-style pre-training with gradient-disentangled embedding sharing,'' 2021, arXiv:2111.09543; published at ICLR 2023.

\bibitem{qwen2025}
{Qwen Team}, ``{Qwen2.5} technical report,'' 2024, arXiv:2412.15115.

\bibitem{grattafiori2024llama}
A.~Grattafiori \emph{et~al.}, ``The {Llama 3} herd of models,'' 2024, arXiv:2407.21783.

\end{thebibliography}

\EOD

\end{document}